\documentclass[letterpaper]{article}
\usepackage[preprint]{aaai2027}
\usepackage[hyphens]{url}
\usepackage{graphicx}
\usepackage{natbib}
\usepackage{caption}
\usepackage{booktabs}
\usepackage{amsmath}
\title{Spatial Context Sensitivity after RLVR in Small Vision-Language Models}
\author{Changyu Lee}
\affiliations{University of Southern California}

\begin{document}

\maketitle

\begin{abstract}
Auxiliary spatial relations can help vision-language models (VLMs) interpret scenes but may also conflict with visual evidence. We compare Qwen3-VL-2B and SmolVLM2-500M before and after reinforcement learning with verifiable rewards (RLVR) on depth and relative-distance questions, presenting each question with no, supportive, or contradictory auxiliary relations and in both answer orders. On held-out SAT and CV-Bench, both Qwen RLVR seeds improve no-context accuracy and widen the supportive-minus-contradictory accuracy gap. SmolVLM's held-out gap widens on SAT but narrows on CV-Bench. On diagnostic subsets selected using training-time reward histories (96 images per model), the order-balanced gap increases by 22.62 and 49.25 percentage points for Qwen and SmolVLM, respectively. Reduced gradient alignment, measured only at the answer order seen during training, is associated with larger order-balanced gap increases (Pearson $r=0.549$ and $0.297$ for Qwen and SmolVLM, respectively). SmolVLM also shows answer-position effects that alter apparent learning gains. These results motivate reporting robustness to incorrect relations and answer-position effects alongside accuracy.
\end{abstract}

\section{Introduction}
Open-vocabulary 3D scene graphs provide structured representations of objects and their relations \citep{gu2024conceptgraphs}. Recent methods retrieve such relations to support visual reasoning and 3D grounding \citep{yu2026openworld,liu2026viewongraph}. However, a model that succeeds when auxiliary relations agree with the image may fail when they are misleading.

Vision-language models (VLMs) can favor text over conflicting visual evidence \citep{deng2025words}, and optimizing for verifiable answer correctness does not necessarily ensure visually grounded reasoning \citep{kancheti2026faithful}. For small VLMs on spatial tasks, higher accuracy may reflect improved spatial judgment, dependence on auxiliary relations, or a preference for a particular answer position \citep{zheng2024multiplechoice,pezeshkpour2024order}.

\begin{figure*}[t]
    \centering
    \includegraphics[width=\textwidth]{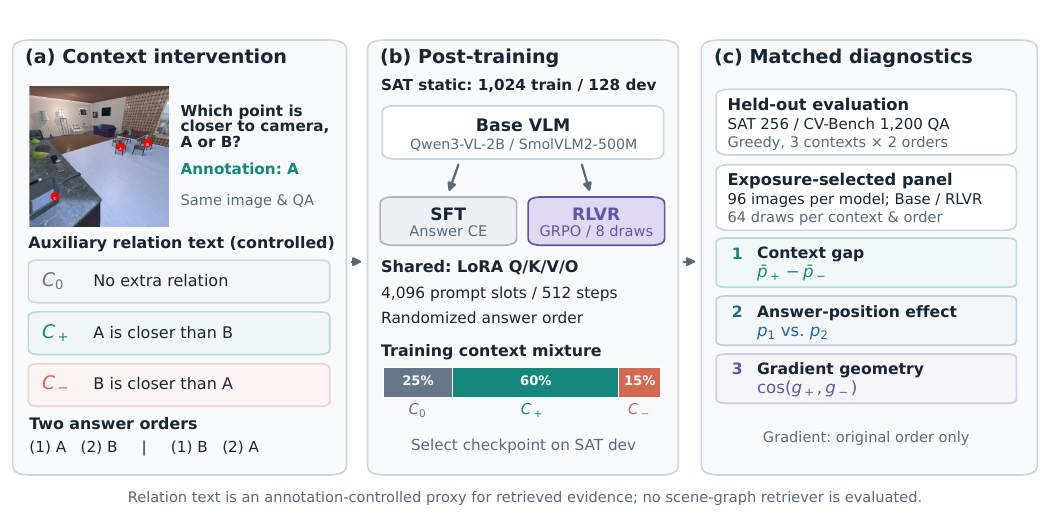}
\caption{Study overview (example from SAT; \citealp{ray2025sat}). We vary relations and option orders for fixed images, questions, and semantic answers. Supervised fine-tuning (SFT) and RLVR each start from the same base checkpoint. Held-out test sets and diagnostic subsets do not overlap; gradients are computed only for the answer order seen during training.}
    \label{fig:overview}
\end{figure*}

We study these possibilities through controlled relational interventions (Fig.~\ref{fig:overview}). Holding the image, question, and semantic answer fixed, we vary relation validity and reverse the displayed options. We ask: (1) Does reinforcement learning with verifiable rewards (RLVR) improve accuracy without increasing sensitivity to incorrect relations? (2) Do these changes persist under answer-order control? (3) Are they associated with local answer-margin gradient geometry? Our contribution is a matched behavioral and gradient-level analysis, not a new training algorithm.

\section{Experimental Setup}
\paragraph{Data and context intervention.}
We select binary depth and relative-distance questions from the static portion of SAT \citep{ray2025sat}. Our custom split contains 1,024 training, 128 development, and 256 test questions, balanced across the two tasks. We group near-duplicate images by perceptual hash (Hamming distance $\leq4$) and assign each group to a single split. As an external benchmark, we use 1,200 3D questions from CV-Bench \citep{tong2024cambrian}. The SAT and CV-Bench test sets contain 254 and 638 image groups, respectively.

For each image-question pair, $C_0$ provides no auxiliary relation, $C_+$ supplies an annotation-consistent relation, and $C_-$ supplies its contradictory counterpart. For example, if A is closer to the camera than B, $C_+$ states that A is closer and $C_-$ that B is closer. The prompt presents the relation as an estimate that may be inaccurate. Option reversal preserves the relation's meaning and the semantic answer. This design isolates the effect of relation validity, using an explicit relation that directly implies the answer; it does not evaluate a scene-graph retriever.

\paragraph{Models and post-training.}
We use Qwen3-VL-2B-Instruct \citep{bai2025qwen3vl} and SmolVLM2-500M-Video-Instruct \citep{marafioti2025smolvlm}, denoted Qwen and SmolVLM. Supervised fine-tuning (SFT) and RLVR are each initialized from the same instruction-tuned checkpoint. We train LoRA adapters \citep{hu2022lora} on the query, key, value, and output projections of the language backbone's attention layers (rank 16, $\alpha=32$, dropout 0.05), using 4,096 sampled prompts (eight per step) over 512 optimizer steps. Tasks are balanced, answer order is randomized uniformly, and $C_0,C_+,C_-$ are sampled with probabilities 0.25, 0.60, and 0.15.

Both methods use AdamW with constant learning rates. SFT minimizes cross-entropy on completion tokens only (learning rate $10^{-4}$). RLVR uses group relative policy optimization (GRPO; \citealp{shao2024deepseekmath}) with eight completions per prompt, temperature 1.0, a binary correctness reward, learning rate $5\times10^{-6}$, KL coefficient 0.02, and clipping parameter $\epsilon=0.2$. Qwen RLVR uses seeds 42 and 43; other runs use seed 42. Checkpoints are saved every 128 steps; we select the one with the highest macro-averaged accuracy over tasks and contexts on the SAT development set, breaking ties in favor of the earlier step.

\paragraph{Behavioral evaluation.}
Held-out evaluation uses greedy decoding (up to 64 new tokens) for all three contexts and both answer orders. Training rewards and checkpoint selection are computed with a strict answer parser. For analysis, we rescore all responses with a normalized numeric parser that accepts every response accepted by the strict parser, as well as additional unambiguously stated numeric answers. We also report key results under the strict parser.

To test whether the models use the image, we also evaluate a fixed subset of 120 CV-Bench questions with the image removed from the input. The text prompt, including the instructions, question, options, and any auxiliary relation, is unchanged. We evaluate the same checkpoints with greedy decoding under all three contexts and both answer orders, and pair each question with its image-present result. CIs for this comparison use 2,000 image-group bootstrap resamples with equal task weights.

\begin{table*}[t]
\centering
\begin{tabular*}{0.94\textwidth}{@{\extracolsep{\fill}}llrrrrrrr@{}}
\toprule
 & & & \multicolumn{3}{c}{CV-Bench} & \multicolumn{3}{c}{SAT} \\
\cmidrule(lr){4-6}\cmidrule(lr){7-9}
Model & Method & Step & $C_0$ & $C_+$ & $C_-$ & $C_0$ & $C_+$ & $C_-$ \\
\midrule
Qwen & Base & -- & 81.88 & 91.92 & 44.92 & 69.53 & 87.50 & 38.87 \\
Qwen & SFT-42 & 512 & 87.17 & 90.96 & 80.75 & 76.76 & 83.20 & 72.07 \\
Qwen & RLVR-42 & 256 & 84.08 & 98.21 & 40.12 & 74.02 & 96.29 & 30.27 \\
Qwen & RLVR-43 & 384 & 84.46 & 97.62 & 44.04 & 73.63 & 95.31 & 33.98 \\
\midrule
SmolVLM & Base & -- & 58.88 & 95.33 & 13.17 & 50.39 & 71.48 & 32.62 \\
SmolVLM & SFT-42 & 512 & 58.17 & 100.00 & 0.00 & 57.62 & 99.80 & 0.98 \\
SmolVLM & RLVR-42 & 384 & 50.88 & 90.67 & 12.54 & 54.88 & 88.48 & 10.74 \\
\bottomrule
\end{tabular*}
\caption{Held-out greedy accuracy (\%), averaged over both answer orders and scored with the normalized parser. Suffixes denote seeds; Step is the checkpoint selected on the SAT development set.}
\label{tab:heldout}
\end{table*}

Let $p_{i,c,o}^{s}$ be the success rate for question $i$, context $c$, displayed gold position $o\in\{1,2\}$, and model $s$ (e.g., Base or RLVR). We define the order-balanced success and context gap as
\begin{equation}
\bar p_{i,c}^{s}=\frac{p_{i,c,1}^{s}+p_{i,c,2}^{s}}{2},
\quad D_i^{s}=\bar p_{i,+}^{s}-\bar p_{i,-}^{s}.
\label{eq:gap}
\end{equation}
A larger $D$ indicates greater sensitivity to relation validity. The misleading-context penalty, $\bar p_{i,0}^s-\bar p_{i,-}^s$, distinguishes the accuracy drop under incorrect relations from the gain under correct ones. On held-out sets, $p$ is the correctness of the single greedy response; paired 95\% confidence intervals (CIs) are computed from 10,000 bootstrap resamples of image groups.

\paragraph{Exposure-selected diagnostics.}
For Qwen seed 43 and SmolVLM seed 42 (both step 384), we select a separate diagnostic subset for each model. A training input is a question with a specific context and answer order. Its mixed-reward exposure is the number of complete GRPO groups (all eight rollouts logged, with no missing or duplicate retries) up to and including the selected checkpoint whose training rewards include both correct and incorrect completions. From inputs with exposure of at least one, we select 48 \emph{anchors} each from $C_0$ and $C_-$ (96 in total), stratified by task and displayed gold position and drawn from distinct image groups. We call the answer order in which an anchor was presented during training its original order, and the opposite order its reversed order. Pairing each anchor with all three contexts in its original order yields 288 matched inputs per model. We sample 64 completions per context, order, and model (Base/RLVR) at temperature 0.8, totaling 147,456 responses across both models (73,728 reused original-order responses and 73,728 newly sampled reversed-order responses). The bootstrap resamples images together with all of their matched conditions. These sampling-based diagnostics are separate from the greedy held-out evaluation.

\begin{figure*}[t]
    \centering
    \includegraphics[width=\textwidth]{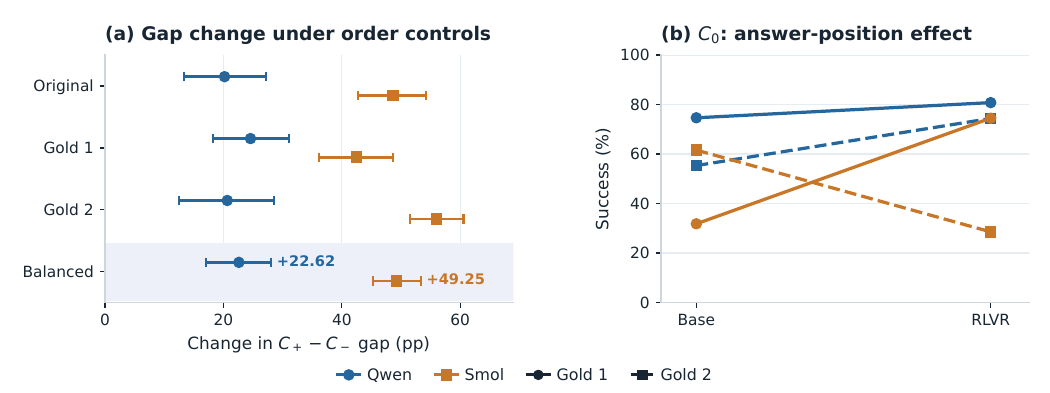}
    \caption{Answer-order-controlled behavior on 96 exposure-selected images per model. (a) Paired changes in the context gap under different order controls; bars show 95\% image-bootstrap CIs. (b) No-context success before and after RLVR, separated by displayed gold position.}
    \label{fig:order}
\end{figure*}

\begin{figure*}[t]
    \centering
    \includegraphics[width=\textwidth]{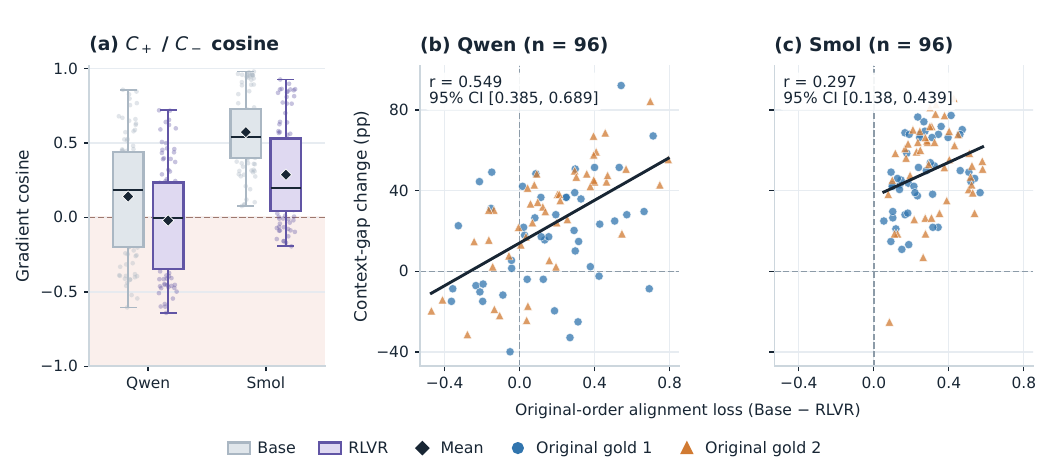}
    \caption{Gradient alignment between $C_+$ and $C_-$ and its relation to behavioral change. (a) Original-order teacher-forced margin cosine similarities on 96 matched images per model; diamonds mark means, and boxes show medians and interquartile ranges. (b,c) Per-image association between the decrease in gradient cosine similarity and the increase in order-balanced context gap. Markers denote original gold position; lines are linear fits shown for visualization only.}
    \label{fig:gradient}
\end{figure*}

\paragraph{Local gradient probe.}
Following the gradient-conflict analysis of \citet{yu2020gradient}, we compare negative answer-margin gradients across contexts for the same correct answer. We attach a LoRA probe (rank 8, $\alpha=16$) to the same attention projections, with fixed $A$ matrices shared across models and $B=0$, so the probe leaves the model output unchanged. Let $\ell_{i,c}^{s}(y)$ denote the mean log-probability of answer-digit tokens given a fixed prefix. We compute
\begin{equation}
g_{i,c}^{s}=\left.\nabla_B
\big[-(\ell_{i,c}^{s}(y_g)-\ell_{i,c}^{s}(y_w))\big]\right|_{B=0},
\label{eq:margin}
\end{equation}
where $y_g$ and $y_w$ are the correct and incorrect displayed answers. Because answers are teacher-forced, the probe yields a gradient for every example, not only for those with correct rollouts. It measures local supervised gradients, not the GRPO updates applied during training.

Let $S_i^s$ denote the cosine similarity between $g_{i,+}^s$ and $g_{i,-}^s$. We relate the paired changes in alignment and behavior:
\begin{equation}
\begin{aligned}
X_i&=S_i^{\mathrm{Base}}-S_i^{\mathrm{RLVR}},\\
Y_i&=D_i^{\mathrm{RLVR}}-D_i^{\mathrm{Base}}.
\end{aligned}
\end{equation}
Gradients are computed for the original order only, whereas $Y_i$ averages over both orders.

\section{Results}
\subsection{Held-Out Accuracy and Context Robustness}
Table~\ref{tab:heldout} shows that both Qwen RLVR seeds improve $C_0$ and $C_+$ accuracy on both benchmarks. However, the $C_+-C_-$ gap increases by 11.08 and 6.58 percentage points (pp) on CV-Bench and 17.38 and 12.70 pp on SAT (seeds 42 and 43, respectively; all four paired 95\% CIs exclude zero). In contrast, Qwen SFT improves $C_-$ accuracy and reduces the gap by 36.79 and 37.50 pp on CV-Bench and SAT, respectively. Thus, improved accuracy without auxiliary relations does not imply robustness when the relation is incorrect.

SmolVLM RLVR's context gap increases by 38.87 pp on SAT but decreases by 4.04 pp on CV-Bench, where the initial gap is 82.17 pp. The latter decrease reflects lower $C_+$ accuracy rather than recovery under $C_-$. SmolVLM SFT attains 100\% and 0\% on CV-Bench $C_+$ and $C_-$, respectively. Thus, strong context sensitivity is not unique to RLVR.

On held-out SAT, the strict and normalized parsers score the same SmolVLM Base $C_0$ responses at 32.62\% and 50.39\%, so the apparent RLVR gain is 22.27 pp under the strict parser but only 4.49 pp under the normalized parser. Both parsers give the same held-out context-gap changes.

Greater sensitivity need not imply that the image is ignored: on the 120-question image-removal subset, Qwen RLVR $C_0$ accuracy is 23.33 pp higher with the image than without it for both seeds.

\subsection{Controlling for Answer Position}
\begin{table}[t]
\centering
\begin{tabular}{lrr}
\toprule
 & Qwen & SmolVLM \\
Condition & Base $\to$ RLVR & Base $\to$ RLVR \\
\midrule
$C_0$ & 65.00 $\to$ 77.58 & 46.71 $\to$ 51.53 \\
$C_+$ & 79.59 $\to$ 98.99 & 58.33 $\to$ 90.61 \\
$C_-$ & 35.06 $\to$ 31.84 & 32.16 $\to$ 15.19 \\
$D$ (pp) & 44.53 $\to$ 67.15 & 26.17 $\to$ 75.42 \\
\bottomrule
\end{tabular}
\caption{Order-balanced sampled success (\%) on 96 diagnostic images per model; $D=C_+-C_-$ is in pp.}
\label{tab:order}
\end{table}

The gap increase persists under order balancing (Table~\ref{tab:order}; Fig.~\ref{fig:order}a): the gap grows by 22.62 pp for Qwen (95\% CI [17.03, 28.04]) and 49.25 pp for SmolVLM ([45.25, 53.32]). It also grows when the gold answer is fixed at either position and under the strict parser (+22.62 and +51.88 pp). The misleading-context penalty increases by 15.80 and 21.79 pp, respectively. Absolute $C_-$ success declines by 3.21 pp for Qwen (CI includes zero) and 16.98 pp for SmolVLM. Neither position bias nor scoring conventions alone account for the larger gap.

However, answer position changes how no-context gains should be interpreted (Fig.~\ref{fig:order}b). SmolVLM's $C_0$ success rises from 31.82\% to 74.50\% at gold position 1 but falls from 61.60\% to 28.56\% at position 2. On held-out CV-Bench $C_0$, SmolVLM RLVR outputs option 1 in 98.96\% of responses. Restricting to parseable responses, diagnostic $C_0$ success changes from 53.09\% to 51.54\% (CI includes zero). None of the 15 original-order SmolVLM anchors that meet our learning criterion (initial success $\leq0.25$, gain $\geq0.25$) still meets it after order balancing. Single-order gains can overstate spatial learning.

\subsection{Context-Conditioned Gradient Geometry}

After RLVR, answer-margin gradients under $C_+$ and $C_-$ become less aligned (Fig.~\ref{fig:gradient}a). The mean cosine similarity between the $C_+$ and $C_-$ gradients decreases from 0.141 to $-0.020$ for Qwen and from 0.574 to 0.288 for SmolVLM. The paired changes, $-0.161$ (95\% CI [$-0.217,-0.113$]) and $-0.286$ ([$-0.314,-0.259$]), are larger in magnitude than those for either pair involving $C_0$. The number of images with a negative cosine rises from 35 to 49 (of 96) for Qwen and from 0 to 20 for SmolVLM. The evidence therefore supports a paired decrease in alignment, not a significantly negative post-RLVR mean.

Figure~\ref{fig:gradient}b--c links geometry to behavior. Pearson correlations between $X_i$ and $Y_i$ are 0.549 (95\% CI [0.385, 0.689]) for Qwen and 0.297 ([0.138, 0.439]) for SmolVLM. In an exploratory regression controlling for initial gap and cosine, task, original gold position, anchor context, and $\log(1+\text{mixed-reward exposure})$, each 0.1 decrease in cosine similarity is associated with a 6.05 pp [4.01, 8.05] and 3.79 pp [0.97, 6.77] larger gap increase for Qwen and SmolVLM, respectively. When $Y_i$ is computed from reversed-order behavior alone, the correlations are 0.273 and $-0.137$ (the latter CI includes zero). The association is therefore not order-invariant and should not be interpreted causally.

\paragraph{Reward variability.}
When diagnostic responses are regrouped into sets of eight per order, the fraction of sets with mixed correctness falls from 60.35\% to 11.76\% for Qwen and from 86.13\% to 38.78\% for SmolVLM. Training logs likewise show more zero-variance reward groups. When all rewards in a group are identical, the group-normalized advantage is zero, although the optimizer update need not be. In a separate original-order rollout pool, only 1 of 96 Qwen and 16 of 96 SmolVLM $C_+$/$C_-$ pairs have at least eight positive-advantage correct completions in both contexts and both models. This scarcity motivates our teacher-forced margin probe.

\section{Discussion and Limitations}
Supportive relations appear in 60\% of training prompts, compared with 15\% for contradictory relations. Without a balanced-context control, we cannot separate distribution effects from those of RLVR. SFT and RLVR are matched in the number of training prompts, but not in generation cost or selected checkpoint step. The model families and diagnostic subsets differ; these results do not isolate model size.

Our binary interventions cover two tasks and do not reflect the errors of actual scene-graph retrievers. Image grouping cannot guarantee scene independence. Exposure-selected subsets are not independent test samples; nominal bootstrap CIs quantify image-level, not seed-level, uncertainty. The local probe uses original orders only, and its association with behavior does not imply that inputs whose success remains low after RLVR are intrinsically unlearnable. Future work should retrain with balanced context proportions and compute gradients under both answer orders.

\section{Conclusion}
Accuracy gains from post-training do not imply robustness to incorrect relations, and both can be confounded by answer-position effects. The larger context gaps persist after order balancing and are accompanied by reduced gradient alignment. We recommend evaluating VLMs that use auxiliary relations (e.g., from scene graphs) under both correct and incorrect relations, counterbalancing answer positions, and reporting context-specific performance.

\section*{Acknowledgments}
Large language models assisted with coding, \LaTeX{} formatting, figure preparation, and manuscript editing. The author takes responsibility for the reported results and conclusions.

\end{document}